\documentclass[11pt]{article}

\usepackage[preprint]{acl}

\usepackage{times}
\usepackage{latexsym}
\usepackage{hyperref}

\usepackage{tabularx}
\usepackage{natbib}
\usepackage{markdown}
\usepackage{booktabs}
\usepackage{multirow}
\usepackage{spverbatim}
\usepackage{longtable}
\usepackage{enumitem}
\usepackage{xcolor}
\usepackage{textcomp}
\usepackage{float}

\usepackage[T1]{fontenc}
\usepackage[utf8]{inputenc}
\usepackage{microtype}
\usepackage{inconsolata}
\usepackage{graphicx}

\title{Rubric Decomposition and Text Grounding \\for Interpretable Educational Free-Text Scoring}

\author{
 \textbf{Daniel Mora \textsuperscript{1,2}},
 \textbf{Julian F. Lohmann\textsuperscript{1}},
 \textbf{Andrea Horbach\textsuperscript{1,2}}
\\
\\
\textsuperscript{1}Leibniz Institute for Science and Mathematics Education, Kiel, Germany\\
\textsuperscript{2}Kiel University, Germany
\\
\small{
\texttt{mora@leibniz-ipn.de}
}
}

\begin{document}
\maketitle
\begin{abstract}
Interpretability is of paramount importance when it comes to models deployed for free-text scoring in educational contexts. Previous research has used LLMs as feature extractors to generate rubric-based feature representations that are later used for training more transparent models. This approach, however, lacks the connection between the LLM-generated feature and the student text, and heavily relies on how the evaluation rubric is constructed. We address both issues by making two major contributions. First, we introduce a text-grounding step during the feature extraction process that increases the interpretability of the approach and enhances the pedagogical value of the feedback. Second, we increase its robustness by decomposing rubrics into a set of evidence-based features regardless of how they are initially constructed. We automatically assess the relevance of the extracted features, as well as manually evaluate their correctness for a subsample. Experiments show that LLM-extracted features combined with linguistic features improve the performance of interpretable models on free-text scoring tasks, and that the extracted features are usually correct, though its degree varies per model and task. These results support the use of LLMs while keeping the scoring pipeline interpretable.
\end{abstract}

\section{Introduction}

Free-text scoring models deployed in educational contexts must not only achieve high performance, but also remain interpretable \cite{EUAIAct2024}. However, the exact degree and form of interpretability varies according to the final audience \cite{khosraviExplainableArtificialIntelligence2022}. For non-technical users (e.g. students and teachers), the use of generative LLMs has the benefit of providing an explanation in natural language, though it imposes a high degree of opacity. Common explanation techniques, such as Chain-of-Thought and self-explanations, have been questioned in terms of their validity \cite{turpinLanguageModelsDont2023,parcalabescuMeasuringFaithfulnessSelfconsistency2024,arcuschinChainofThoughtReasoningWild2025}.

One effective way to overcome this opacity while retaining the capabilities of LLMs is to leverage them as feature extractors \cite{malbergFELIXAutomaticInterpretable2024,balekLLMbasedFeatureGeneration2025,eltanboulyTRATESTraitSpecificRubricAssisted2025}, thus placing them as a component of a larger pipeline, instead of completely relying on an end-to-end scoring process (e.g. zero-shot prompting). The main intuition is that the LLM generates a set of low-level questions based on the rubric criteria. Then, the model answers each one of those questions for each input text, which is converted into a feature vector. Lastly, these interpretable features are used to train an inherently interpretable model (e.g. linear regressor). This design allows the system to benefit from the higher-level capabilities of the LLM without sacrificing interpretability.

Although promising, this approach has two main issues. Firstly, it compromises its interpretability because it lacks a connection between the extracted features and the student text. Secondly, it is highly dependent on how the evaluation rubric is constructed, particularly whether it contains content-based statements or latent evaluation criteria. We address both issues through two complementary improvements:

\paragraph{Text Grounding:} We introduce a text-grounding step that prompts the LLM to identify supporting evidence from the student text. This increases the explainability of the model, and is also pedagogically valuable, as such evidence supports meaningful feedback.

\paragraph{Evidence-based Rubric Operationalization:} We operationalize the rubric into a set of features that can be supported by textual evidence from the student answer. This improvement makes the rubric-based feature extraction process more robust against different rubric constructions, either content-based that measure factual coverage (e.g. \textit{The answer specifies the amount of vinegar used in the experiment}) or holistic rubrics that target at latent components (e.g., \textit{The answer is awkward and fragmented}).

We evaluate the proposed approach at its different steps across two tasks, Automated Essay Scoring and Short-Answer Scoring, on their respective ASAP datasets, using LLMs as feature extractors. We automatically evaluate the specificity of the model by measuring its textual faithfulness and consistency, and the effectiveness of the extracted features. Additionally, we carry out a manual evaluation regarding the correctness of the extracted features.

\section{Related Work}
\label{sec:related-work}

\paragraph{Free-Text Scoring:}

Free-text scoring is the task of assigning a score to a student's written response, typically in the form of either Short-Answer Scoring (SAS) or automated Essay Scoring (AES). LLMs have been widely adopted as judges for these tasks due to their flexibility \cite{mizumotoExploringPotentialUsing2023,mansourCanLargeLanguage2024,stahlExploringLLMPrompting2024,chamiehLLMsShortAnswer2024,frederickeneyeAdvancesAutoGradingLarge2025}. The integration of evaluation rubrics into LLM-based scoring has also been explored as a way of making the scoring prediction more explicit and tailored to valid pedagogical constructs \cite{kumarAutomatedEssayScoring2021,yooDREsSDatasetRubricbased2024,yoshidaWeNeedDetailed2025,kuciaLLMEssayScoring2026}.

\paragraph{LLM as Feature Extractor:}
In order to increase the interpretability of the scoring pipeline while retaining the LLM capabilities, using them as feature extractors has been beneficial for text-based tasks compared to traditional and embeddings-based features \cite{malbergFELIXAutomaticInterpretable2024,balekLLMbasedFeatureGeneration2025}. In this approach, the LLM represents unstructured text into a small set of interpretable features that are subsequently used by a more transparent downstream model.

Within free-text scoring, \citet{urrutiaUnsupervisedAutomaticShort2025} propose a weakly supervised approach in which a linear regressor is trained on a small set of interpretable features. These features are formulated as binary questions, which are automatically generated  \cite{urrutiaDeepNaturalLanguage2023} based on a subset of training samples and specified by domain experts. 

Similarly, \citet{eltanboulyTRATESTraitSpecificRubricAssisted2025} use LLMs as feature extractors for cross-prompt, trait-level essay scoring. In their approach, trait-specific rubrics are decomposed into assessment questions that are answered by an LLM using three ordinal closed categories (\textit{high}, \textit{medium}, \textit{low}) rather than binary answers. Their results show that combining LLM-derived features with traditional linguistic features (e.g. surface-level statistics) yield the strongest cross-prompt scoring performance. 

Closely related, \citet{brunoExplainableWritingScores2025} derive construct-relevant subtrait features for narrative writing from subtraits defined in the Common Core standards. For each subtrait, an LLM constructs a five-point scoring rubric that is then used to score each essay. These LLM-generated subtrait scores are then used as features to train an interpretable downstream model.

These approaches demonstrate that the use of LLMs as feature extractors has the potential to increase the interpretability of the scoring pipeline while achieving high performance. However, the extracted features are not explicitly linked to the student text, and the set of features remains dependent on how the rubric is constructed. Our research extends this feature-based approach by grounding the extracted features in the student text and by decomposing the rubric into evidence-based features.

\section{Methodology}
\label{sec:method}

Our approach combines the capabilities of LLMs with the transparency of interpretable models for free-text scoring. As in previous work \cite{eltanboulyTRATESTraitSpecificRubricAssisted2025,brunoExplainableWritingScores2025,urrutiaUnsupervisedAutomaticShort2025}, the pipeline consists of four main steps: feature generation, feature extraction, training, and explanation.

\begin{figure*}[ht]
    \centering
    \includegraphics[width=1\linewidth]{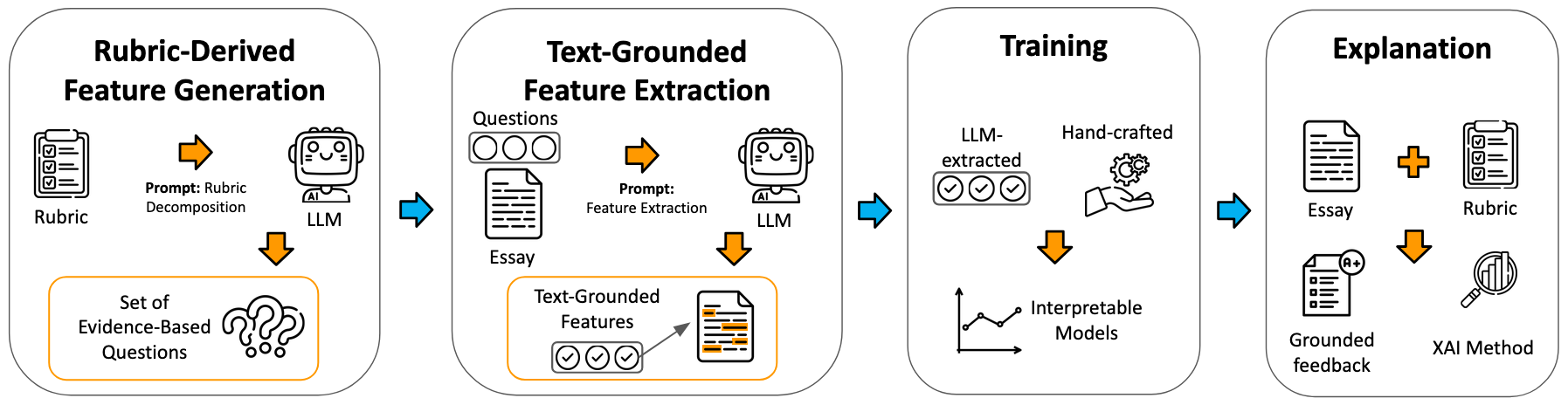}
    \caption{Overview of the interpretable rubric-based feature extraction pipeline. (1) The evaluation rubric is decomposed into a set of evidence-based questions. (2) The model extracts the features and grounds them in the student text. (3) The extracted features are used to train an interpretable downstream scoring model. (4) The predicted score is accompanied with an explanation composed of low-level grounded rubric-derived questions. Our main contributions focus on the first two stages: rubric decomposition and text-grounding feature extraction.}
    \label{fig:overview}
\end{figure*}

We keep the same structure and overall pipeline, but improve the approach in two dimensions, as shown in Figure \ref{fig:overview}. In the second step, we introduce a text grounding step that prompts the model to extract supporting evidence (e.g., text spans) in order to directly link the extracted feature and the answer.

Adding text grounding, however, requires rubric-based questions to be operationalized in terms of explicit evidence, which mainly depends on how the rubric is constructed. We propose a rubric prompting strategy that decomposes each rubric criterion into a concrete set of evidence which, when grouped together, assesses the criterion as a whole, regardless of how it is initially constructed.

\subsection{LLM as Feature Extractor}

\paragraph{Step 1 -- Rubric-Derived Feature Generation:} 
The first step consists of disaggregating the rubric into low-level binary questions, based on the intuition that concrete and specific questions are easier to evaluate and interpret than using the LLM as a judge. The LLM is given the original rubric as is and instructed to generate as many questions as necessary to cover the evaluation criteria.

Given that we later ground the features in the text, they need to target observable evidence. This poses a challenge for holistic rubrics that distinguish scoring levels through qualitative descriptors. For example, the aspect \textit{audience awareness} in Prompt 1 of the AES dataset is evaluated across levels using \textit{no, little, some, adequate, consistent, heightened}. Such distinctions cannot be directly grounded in text spans, as they require a holistic interpretation of the response.

To address this limitation, we propose a prompting strategy that decomposes holistic rubric aspects into concrete, text-grounded evidence types. The LLM first identifies the aspects evaluated across scoring levels and determines whether each aspect can be evaluated locally from a text span or requires a global interpretation. For global aspects, the LLM further derives observable evidence types, each formulated as a binary question. This intermediate step thus translates latent aspects into a set of concrete evidence that collectively determines if the aspect is met.

Following with \textit{audience awareness}, that means replacing the holistic question (e.g. \textit{Does the answer show \textbf{some} awareness of the audience?}) with a set of more concrete evidence (e.g., \textit{Does the answer include a \textbf{formal salutation} to the readers of the local newspaper?}). 

\paragraph{Step 2 -- Text-Grounded Feature Extraction:} 
In the second step, the LLM answers each one of the questions previously generated, and provides any supporting evidence from the student answer. This process generates feature representations that are both pedagogically aligned as they are based on the evaluation rubric, interpretable as they are written in human language, and grounded to the student text as any relevant evidence is also extracted. Each input text, therefore, is represented as a sequence of binary answers (yes/no) and a sequence of supporting evidence for each answer when appropriate.

\paragraph{Step 3 -- Training Interpretable Model:}
The extracted features are then used to train interpretable scoring models. The main benefit is that simpler models are easier to explain and interpret, while using features formulated in human language that are directly related to the evaluation rubric.

\paragraph{Step 4 -- Explanation:}
Lastly, new predictions can be provided with an explanation of the model. The appropriate level and form of explanation will depend on the intended user. For instance, low-level questions along with specific text spans may be useful for providing feedback to individual students, while model-level explanations can be useful for teachers identify patterns across the class.

\subsection{Datasets}

We run our experiments on the two publicly available ASAP datasets: ASAP-AES \cite{asap-aes} for essay scoring, and ASAP-SAS \cite{asap-sas} for short-answer scoring. Both datasets are composed of texts written by students (7th to 10th grade) that answer various task prompts. In our evaluation, we use the holistic scores. 

The \textbf{AES} dataset consists of eight task prompts assessing students' argumentative, narrative, and expository writing skills. The \textbf{SAS} dataset consists of ten task prompts assessing the knowledge acquired by the student on specific subjects, namely science and language arts. Appendix \ref{app:datasets} summarizes core dataset statistics.

Each task prompt includes an evaluation rubric that can be categorized as content-based or holistic depending on the target criteria and evaluation scheme. Rubrics from SAS tend to contain a predefined set of statements to be verified against the student's answer, providing an exhaustive list of valid content. In contrast, rubrics from AES focus on latent aspects that are difficult to assess based on individual statements and instead require a more holistic approach.

\subsection{Large Language Models}

\paragraph{Models:}

We focus on publicly available LLMs as they are more accessible for practical deployment and reproducible experimentation. Specifically, we use \texttt{Qwen3-14B}, \texttt{Gemma3-12B}, and \texttt{Llama3.1-8B}, accessed through the Hugging Face library\footnote{\href{https://huggingface.co/Qwen/Qwen3-14B}{Qwen3-14B}, \href{https://huggingface.co/google/gemma-3-12b-it}{Gemma-3-12b-it}, \href{https://huggingface.co/meta-llama/Llama-3.1-8B-Instruct}{Llama-3.1-8B-Instruct}} \cite{wolf2020huggingfacestransformersstateoftheartnatural} and deployed using the vLLM framework \cite{kwon2023efficient}. Model hyperparameters are detailed in Appendix \ref{app:llm-hyperparameters}. We also report on inference cost in Appendix \ref{app:inference-cost}.

\paragraph{Prompting:} 

We make use of LLMs at three steps in the scoring process: feature generation, feature extraction, and zero-shot. The latter is not used in the pipeline from Figure \ref{fig:overview}, but as a baseline comparison. Each of them is addressed through an individual prompt that is built based on previous research \cite{stahlExploringLLMPrompting2024,mansourCanLargeLanguage2024,haradaAutomatedRefinementEssay2025} and adjusted based on preliminary results obtained using a stratified subset of 500 samples following two criteria: does the model follow the main instructions, and does it provide an answer in the required format. The prompt is structured into the following sections: role and task definition, evaluation framework, procedure, required output format, and assignment. All prompts are in Appendix \ref{app:prompts}.

\section{Experimental Methodology}
\label{sec:exp-study}

We evaluate the feature extraction process (step 2 from Figure \ref{fig:overview}) considering the specificity when referring to the student text and effectiveness for training scoring models.

In order to select a model for generating the set of questions (step 1 from Figure \ref{fig:overview}), we qualitatively compare the generated questions using all models for four distinct task prompts (1 and 3 from AES and 5 and 8 from SAS) as they cover different tasks and rubric types. We manually screen the sets that are faithful to the rubric, cover all evaluated aspects, and evaluate if the answers to the generated questions can be supported by text spans. The model Qwen3 performs best according to these criteria. A sample and total number of generated questions per prompt are shown in Appendix \ref{app:generated_questions}.

\subsection{Specificity}

We evaluate the specificity of the features extracted by the model by assessing its textual faithfulness and consistency across independent feature extraction runs.

\paragraph{Textual Faithfulness:} We measure whether each extracted evidence provided by the LLM corresponds to the student text. For each evidence, we compute the proportion of the longest contiguous matching span contained in the student answer, after normalizing and tokenizing both texts with Stanza\footnote{v1.10.1, using the pretrained English combined models.} \cite{qiStanzaPythonNatural2020}. This measure assesses whether the model is actually copying from the source text rather than paraphrasing or hallucinating supporting evidence.

\paragraph{Consistency:} We additionally evaluate whether the model is consistent during the feature extraction process across three independent runs. For the binary answers, we measure Krippendorff's $\alpha$ value. For the supporting evidence, we measure both exact agreement and pairwise overlap using token-level F1. For each question, the extracted evidence is represented as the set of tokens matching the student text, regardless of whether the evidence comes from a single or multiple spans. We compute pairwise F1 scores between runs and average them across the entire dataset, considering only pairs in which at least one run extracts supporting evidence. These measures assess how consistently the model assigns the same feature values and identifies the same evidence spans as supporting evidence.

\subsection{Relevance}

In order to automatically evaluate the relevance of the extracted features, we compare the performance of different scoring models using QWK \cite{cohenWeightedKappaNominal1968} as the primary evaluation metric on a 5-fold stratified cross validation setup. During training, target scores are normalized within the range [0-1] and restored to their original scale when computing the evaluation metrics. Any failed feature extraction is imputed during training.

\paragraph{Relevance of Feature Representations:} We measure the relevance of the extracted binary features by comparing the performance of six interpretable models on short-answer and essay scoring using three sets of text representations: (1) baseline linguistic features, (2) the LLM-extracted features, (3) and their combination. We also compare performance against that of LLMs used in a zero-shot setting.

For short-answer scoring, the baseline linguistic features consist of ngrams computed using ScikitLearn \cite{pedregosaScikitlearnMachineLearning2011}. For essay scoring, we use a collection of 220 handcrafted linguistic features that capture grammatical, semantic, error- and length-based properties of the text \cite{lohmannNeuralNetworksLinguistic2025}. Handcrafted features are scaled and features with a correlation above 0.9 are removed. Model hyperparameter tuning is done per feature set, based on the best results across prompts using a stratified subsample of 100 instances per prompt. This subsample is later excluded during the evaluation. Specific hyperparameters per model are detailed in Appendix \ref{app:trained-hyperparameters}.

\paragraph{Relevance of Text Grounding:} We use a transformer-based model\footnote{distilbert-base-uncased} in a perturbation-based setup to assess whether the extracted text spans capture information relevant for automated scoring. We expect this approach to be more effective on SAS, where the main content can be preserved, than for AES, where truncating longer essays may substantially alter their discourse structure. For that reason, it is worth noting that relevance in this context does not equal usefulness for human raters. 

The perturbation-based setup compares the model's performance when provided with the full student response, only the extracted relevant fragments, and only the non-relevant fragments. We freeze the encoder and train a regression head composed of four linear layers with ReLU activations and dropout (0.2), using a learning rate of 2e-3 and mean squared error (MSE) as the loss function.

\section{Results of the Experimental Study}
\label{sec:exp-study-results}

This section presents the results of the automatic evaluation of the extracted features in terms of their specificity and relevance.

\subsection{Specificity Results}

\paragraph{Textual Faithfulness:}

Table \ref{tab:overlap} summarizes how faithfull LLMs are when extracting evidence from the student text as the percentage distribution of the longest contiguous span. Percentages are calculated relative to the total number of evidence extracted by each model. An overlap score of 1.0 indicates that the complete evidence occurs in the student text, while lower values indicate that only part of the evidence can be matched.

Gemma3 and Qwen3 models extract evidence with at least 0.95 contiguous overlap with the student text in more than 90\% of the cases. Evidence with less than 0.50 overlap is rare for both models, accounting for roughly 2\% of all extracted evidence on average. In contrast, Llama3.1 does not reach an overlap score higher than 0.80, particularly on AES dataset, where almost 9\% of the extracted evidence has an overlap score of less than 0.50.

\begin{table}[t]
\centering
\begin{tabular}{llrrrrrrr}
\toprule
Dataset & Overlap & G3 & Q3 & L3 \\
\midrule
\multirow{3}{*}{AES}
& $[0.95, 1.00]$ & 93.9 & 92.7 & 76.7 \\
& $[0.50, 0.95)$ & 4.8 & 5.6 & 14.6 \\
& $[0.00, 0.50)$ & 1.3 & 1.7 & 8.7 \\
\midrule
\multirow{3}{*}{SAS}
& $[0.95, 1.00]$ & 89.8 & 90.7 & 78.6 \\
& $[0.50, 0.95)$ & 5.6 & 7.9 & 16.0 \\
& $[0.00, 0.50)$ & 4.6 & 1.4 & 5.4 \\
\bottomrule
\end{tabular}
\caption{Percentage distribution of the longest contiguous overlap between extracted evidence and the student text per model and dataset. G3: Gemma3, Q3: Qwen3, L3: Llama3.1}
\label{tab:overlap}
\end{table}

\paragraph{Consistency:}

Table \ref{tab:consistency} shows how consistent models are when extracting features considering three independent runs averaged per dataset. Regarding binary answers, Krippendorff's $\alpha$ shows that none of the models is perfectly consistent across independent runs. Gemma3 and Qwen3 are the most consistent overall, reaching an average $\alpha$ score of 0.89 on AES and 0.96 on SAS. Llama3.1 is the least consistent, with an average $\alpha$ of 0.77 and 0.84, respectively.

Regarding evidence extraction, Gemma3 and Qwen3 show high consistency across runs. On AES, Gemma3 and Qwen3 achieve a token-level pairwise F1 of 0.91 and 0.88, respectively, with exact agreement rates of 0.61 and 0.44. On SAS, both models achieve an F1 of 0.96 and exact agreement rates of 0.77 and 0.82, respectively. Llama3.1 shows the lowest evidence consistency, particularly on AES, where it achieves an average F1 score of 0.73. Its exact agreement is also lower, reaching 0.38 on AES and 0.58 on SAS.

\begin{table}[t]
\centering
\begin{tabular}{llccc}
\toprule
Dataset & Dimension & G3 & Q3 & L3 \\
\midrule
\multirow{3}{*}{AES}
    & Binary ($\alpha$)     & 0.89 & 0.89 & 0.77 \\
    & Evidence (F1)         & 0.91 & 0.88 & 0.73 \\
    & Evidence (Ex.)        & 0.61 & 0.44 & 0.38 \\
\midrule
\multirow{3}{*}{SAS}
    & Binary ($\alpha$)     & 0.96 & 0.96 & 0.84 \\
    & Evidence (F1)         & 0.96 & 0.96 & 0.85 \\
    & Evidence (Ex.)        & 0.77 & 0.82 & 0.58 \\
\bottomrule
\end{tabular}
\caption{Consistency across three independent runs. Binary feature consistency is measured using Krippendorff's $\alpha$. Evidence consistency is measured using token-level pairwise F1 and exact agreement. G3: Gemma3, Q3: Qwen3, L3: Llama3.1.}
\label{tab:consistency}
\end{table}

\subsection{Relevance Results}

\paragraph{Feature Representations:}

Table \ref{tab:qwk-per-task-prompt} depicts the averaged results of six interpretable models per task prompt using three feature sets: baseline linguistic features, LLM-extracted features, and their combination. It also reports the results obtained by using the LLM as a judge in a zero-shot prompting setup. 

Results show modest but consistent gains in performance when combining baseline linguistic features and LLM-extracted features for almost all prompts, although there is a difference between datasets. For AES, the average improvement in QWK ranges from 0.018 for Llama3.1 to 0.023 for Qwen3. For SAS, the improvement is larger, ranging from 0.033 for Llama3.1 to 0.059 for Gemma3. Across prompts and trained models, the average improvements are statistically significant for all three LLMs on both datasets (95\% confidence intervals from paired bootstrap resampling).

\begin{figure}
    \centering
    \includegraphics[width=1.0\linewidth]{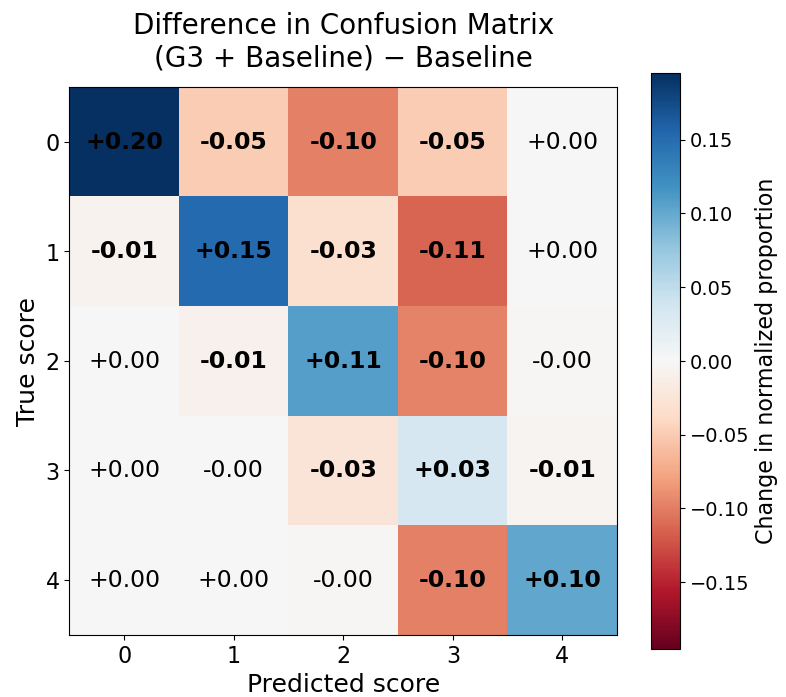}
    \caption{Difference between the normalized confusion matrices of the Gradient Boosting model trained with (Gemma3-extracted + Baseline) and with Baseline features only for AES Prompt 6.}
    \label{fig:cm}
\end{figure}

Figure \ref{fig:cm} presents the difference between the confusion matrices of a particular model trained using the combination of LLM-extracted and baseline linguistic features, and baseline linguistic features only, for AES Prompt 6. The gain in performance comes from a more balanced prediction of almost all scores, with the largest improvement for the lowest one.

In the zero-shot prompting setup, the LLM achieves average QWK scores 0.32 and 0.06 below the baseline for AES and SAS, respectively. Compared to the combined features set, this difference increases to 0.34 for AES and 0.11 for SAS across models. This suggests that using the LLM as feature extractor can improve the performance of the model while retaining the interpretability of the scoring pipeline, and that it is more effective for short-answer scoring than for essay scoring.

Regarding the shallow models trained, all of them exhibit the same pattern across the different feature sets, although the difference compared to the baseline varies slightly. Gradient Boosting and Ridge Regressor achieve the highest and similar average performance for AES and SAS, with an averaged QWK of 0.74 and 0.62, respectively.

\begin{table*}[t]
\centering
\small
\begin{tabular}{lrrrrrrrrrr}
\toprule
Dataset & B. & G3+B & G3 & G3-zs & Q3+B & Q3 & Q3-zs & L3+B & L3 & L3-zs \\
\midrule
AES-1  & 0.72 & 0.72 & 0.18 & 0.19 & 0.72 & 0.32 & 0.33 & \textbf{0.73} & 0.33 & 0.26 \\
AES-2  & 0.69 & 0.69 & 0.43 & 0.44 & \textbf{0.70} & 0.48 & 0.35 & 0.69 & 0.50 & 0.50 \\
AES-3  & 0.59 & 0.57 & 0.34 & 0.33 & 0.58 & 0.27 & 0.40 & 0.58 & 0.37 & 0.34 \\
AES-4  & 0.68 & \textbf{0.74} & 0.67 & 0.50 & \textbf{0.74} & 0.62 & 0.39 & \textbf{0.72} & 0.59 & 0.55 \\
AES-5  & 0.77 & \textbf{0.78} & 0.58 & 0.51 & \textbf{0.78} & 0.56 & 0.43 & \textbf{0.78} & 0.57 & 0.53 \\
AES-6  & 0.67 & \textbf{0.76} & 0.69 & 0.56 & \textbf{0.75} & 0.70 & 0.47 & \textbf{0.75} & 0.68 & 0.64 \\
AES-7  & 0.76 & \textbf{0.77} & 0.53 & 0.23 & \textbf{0.78} & 0.57 & 0.20 & \textbf{0.77} & 0.40 & 0.11 \\
AES-8  & 0.70 & 0.70 & 0.52 & 0.13 & \textbf{0.71} & 0.52 & 0.30 & 0.70 & 0.39 & 0.28 \\
\midrule
SAS-1  & 0.65 & \textbf{0.73} & 0.68 & 0.58 & \textbf{0.73} & 0.71 & 0.67 & \textbf{0.73} & 0.69 & 0.46 \\
SAS-2  & 0.45 & 0.59 & \textbf{0.60} & 0.54 & 0.66 & \textbf{0.70} & 0.52 & \textbf{0.50} & 0.47 & 0.34 \\
SAS-3  & 0.07 & 0.05 & 0.00 & 0.16 & 0.06 & 0.00 & 0.12 & 0.05 & 0.01 & 0.13 \\
SAS-4  & 0.45 & \textbf{0.53} & 0.44 & 0.36 & \textbf{0.47} & 0.29 & 0.33 & \textbf{0.53} & 0.42 & 0.45 \\
SAS-5  & 0.66 & \textbf{0.70} & \textbf{0.70} & 0.66 & 0.67 & 0.63 & \textbf{0.70} & \textbf{0.67} & 0.49 & 0.64 \\
SAS-6  & 0.74 & \textbf{0.75} & 0.64 & 0.59 & \textbf{0.76} & 0.69 & 0.68 & 0.72 & 0.58 & 0.65 \\
SAS-7  & 0.47 & \textbf{0.49} & 0.24 & 0.10 & \textbf{0.52} & 0.34 & 0.18 & \textbf{0.48} & 0.24 & 0.28 \\
SAS-8  & 0.42 & \textbf{0.50} & 0.25 & \textbf{0.50} & \textbf{0.46} & 0.42 & 0.31 & 0.42 & 0.19 & 0.34 \\
SAS-9  & 0.59 & \textbf{0.65} & 0.56 & 0.60 & 0.56 & 0.42 & 0.41 & \textbf{0.66} & 0.52 & 0.55 \\
SAS-10 & 0.56 & \textbf{0.66} & 0.64 & 0.39 & \textbf{0.72} & \textbf{0.72} & 0.54 & \textbf{0.63} & 0.23 & 0.54 \\
\bottomrule
\end{tabular}
\caption{Performance (5-fold cv) in terms of QWK per task prompt averaged across trained models when using baseline features (B), LLM-extracted features, or their combination (+B). Highlighted in bold the best result over the baseline per model. G3: Gemma3, Q3: Qwen3, L3: Llama3.1, zs: zero-shot.}
\label{tab:qwk-per-task-prompt}
\end{table*}

\paragraph{Text Grounding:}

Table \ref{tab:qwk-transformer} shows the results when training a regression head on top of a transformer-based model on a perturbation-based setup using all input text, only the relevant or only the irrelevant text spans provided by the LLM.

As expected, the use of the entire input text is more beneficial in terms of performance than using isolated fragments, given that truncating the input text alters the meaning and syntactic structure. This is more notorious for AES, in which the decrease compared to the baseline is of 0.14 QWK on average, regardless of training on relevant or irrelevant text spans.

For short-answer scoring, however, training using only relevant text yields higher performance than using the non-relevant text by an average of 0.22 QWK, which suggests that the most relevant content is preserved while noise is removed. This gain may be explained by the fact that these prompts focus on content that is often contained within specific statements, which are extracted by the LLM. At the same time, irrelevant text spans omit much of this task-specific content and therefore yield the lowest performance across all prompts and LLMs. 

Considering each LLM independently, the relevant text spans extracted by Gemma3 achieve higher performance compared to its irrelevant counterpart for both scoring tasks. Relevant spans of Qwen3 and Llama3.1, on the contrary, only show higher performance on SAS, but not on AES, in which training using irrelevant text spans was higher than relevant-only by 0.02. Llama3.1 shows the smallest gain, likely due to the factor that during the extraction process less evidence is extracted and part of it is discarded due to not corresponding to the actual student text, as seen in Table \ref{tab:overlap}.

\begin{table*}[t]
\centering
\begin{tabular}{lcrrrrrr}
\toprule
& 
& \multicolumn{2}{c}{Gemma3} 
& \multicolumn{2}{c}{Qwen3} 
& \multicolumn{2}{c}{Llama3.1} \\
\cmidrule(lr){3-4}
\cmidrule(lr){5-6}
\cmidrule(lr){7-8}
Dataset 
& Base
& Relevant & Irrelevant 
& Relevant & Irrelevant 
& Relevant & Irrelevant \\
\midrule
AES & 0.70 & \textbf{0.58} & 0.57 & 0.55 & \textbf{0.56} & 0.54 & \textbf{0.59} \\
SAS & 0.52 & \textbf{0.49} & 0.24 & \textbf{0.49} & 0.26 & \textbf{0.44} & 0.26 \\
\bottomrule
\end{tabular}
\caption{Performance (5-fold cv) in terms of QWK averaged across task prompts when training a transformer-based model in a perturbation-based setup. Base uses all the input text. Relevant uses the extracted text spans by the LLM. Irrelevant uses the non-selected text spans. Highlighted in bold the best ablated setup per model.}
\label{tab:qwk-transformer}
\end{table*}

\section{Human Evaluation}
\label{sec:human-evaluation}

Three student annotators\footnote{Compensated in accordance with their institution's standard rates.} with high proficiency in English as a second language manually evaluate the extracted features by Qwen3 checking both the correctness of the answers and the supporting evidence. We consider a total of 400 instances, obtained by randomly sampling 100 instances from four different prompts (1 and 3 from AES, and 5 and 8 from SAS) as they vary in the task and rubric type. Each instance corresponds to the features extracted from a single essay: the answer to the low-level question and supporting evidence, if available. Out of the 400 samples, 106 contain evidence.

Each annotator independently evaluates the extracted features by addressing two sequential questions: (1) is the answer correct, and (2) if supporting evidence is provided, is it correct? Both responses are rated on a four-point Likert scale, detailed in Appendix \ref{app:human-ann}.

\section{Results of the Human Evaluation}
\label{sec:human-evaluation-results}

\begin{figure}
    \centering
    \includegraphics[width=1.0\linewidth]{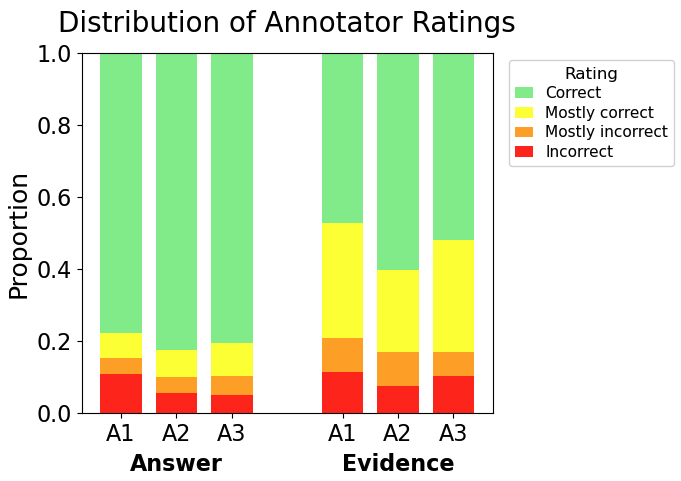}
    \caption{Distribution of annotation across ratings per annotator for the correctness of the answer (left) and the evidence (right).}
    \label{fig:ann-distr}
\end{figure}

Figure \ref{fig:ann-distr} shows the results of the human evaluation as the aggregation of the annotators' ratings at the instance level for both criteria: answer and supporting evidence correctness. We also report the IAA in Table \ref{tab:agreement} using exact and adjacent agreement ($\pm 1$), and Spearman's rank correlation.

Regarding the correctness of the binary answer, annotators found that the model provides a correct answer in almost 80\% of instances, while approximately 8\% were rated as almost correct. Inter-annotator agreement is also high, with a mean pairwise exact agreement of 0.75 and a mean adjacent agreement of 0.89.

Considering the extracted evidence, annotators rated on average 53.1\% of the extracted evidence as correct and 28.6\% as mostly correct. In this case, however, the lower 0.52 mean pairwise exact agreement indicates greater variability between annotators in how the relevance of the extracted evidence is assessed. Adjacent agreement reaches 0.87, which suggests that the disagreement is between neighbouring ratings. Further disagreement occurs 4.4\% on average across annotator pairs. The mean Spearman correlation of 0.41 indicates a moderate consistency in how annotators rank the instances. 

The lower human agreement when assessing the extracted evidence aligns with the lower consistency of the models across independent feature extraction runs, suggesting that the assessment and extraction of supporting evidence are generally more variable. Even though most of the extracted features are correct, roughly 20\% of both the answers and evidence are incorrect. Therefore, they should be validated before being incorporated into any form of feedback.

\begin{table}[ht]
\centering
\begin{tabular}{lcc}
\hline
\textbf{Metric} & \textbf{A} & \textbf{E} \\
\hline
Exact agreement    & 0.75 & 0.52 \\
Adjacent agreement & 0.89 & 0.87 \\
Spearman $\rho$    & 0.41 & 0.41 \\
\hline
\end{tabular}
\caption{Mean pairwise inter-annotator agreement for answer correctness (A) and supporting evidence correctness (E).}
\label{tab:agreement}
\end{table}

\section{Conclusion}
\label{sec:conclusion}

This research addresses two main issues when using LLMs as rubric-based feature extractors for free-text scoring. First, we ground extracted features in the student text, increasing the interpretability of the approach and enhancing the pedagogical value of the resulting feedback. Second, we increase the robustness by introducing a prompting strategy that decomposes the rubric into a set of evidence-based features regardless of how it is constructed.

Specificity results indicate models achieve higher faithfulness and consistency when extracting features from shorter and more content-focused answers (SAS), than from longer and more subtle responses (AES), which result in greater variation. Regarding specific models, Gemma3 and Qwen3 show similar and best results, correctly referring to the student text, and consistent across independent runs.

Relevance results show that shallow interpretable models achieve higher performance when combining linguistic features with LLM-extracted features, suggesting that they complement each other for both short-answer as well as essay scoring. Regarding transformer-based models trained on extracted text spans, results show that mainly for short-answer scoring the evidence extracted preserves the main content while removing noise.

The human evaluation results indicate that Qwen3 is more accurate in answering the low-level binary question than in identifying the corresponding supporting evidence. Despite its high correctness rate, almost one fifth of extracted features are incorrect, therefore they need to be validated before using them in an educational setting.

\section*{Limitations}

\paragraph{Inference Cost:}

Using LLMs as feature extractors is computationally expensive. The inference cost (see Appendix \ref{app:inference-cost}) shows that the approach requires a high-end GPU, making it less viable if computational resources are limited.

\paragraph{Output Errors:} A small proportion of samples are imputed during training because their extraction fails due to unrecoverable output format or the model not following instructions. On average across prompts, Gemma3 and Qwen3 present fewer than 0.05\% of failed samples, whereas Llama3.1 presents 3.5\%.

\paragraph{Models and Feature Representations:} Another limitation is that our results are based on three small to medium-size LLMs, and architectures used to evaluate the extracted features should be considered as baseline models for free-text scoring. Additionally, the extracted features are derived from a single set of questions. Using different models or generation runs to construct this question set could produce different feature representations, thus different downstream results.

\section*{Ethical Consideration}
This study uses publicly available datasets and models that adhere to established ethical guidelines. Although our experimental design and evaluation procedure do not intentionally introduce additional bias or fairness risks, we acknowledge that the results may still reflect biases inherent in the underlying data or models. We highlight the need for more transparent scoring pipeline, and we hope that our findings contribute to developing more transparent and reliable free-text scoring systems.

\section*{Declaration on Generative AI}
During the preparation of this work, the authors used Generative AI in order to check grammar and spelling, formatting LaTex tables, and debugging the code. After using these tools, the authors reviewed and edited the content as needed and take full responsibility for the publication’s content.

\bibliography{references}

\appendix

%%%%%%%%%%%%%%%%%%%%%%%%
% DATASETS
%%%%%%%%%%%%%%%%%%%%%%%%
\section{ASAP Datasets}
\label{app:datasets}

Table \ref{tab:aes_statistics} and \ref{tab:sas_statistics} summarizes the datasets core statistics per prompt.

\begin{table}
\centering
\small
\begin{tabular}{crrrrr}
\toprule
\textbf{Set} & \textbf{N} & \textbf{Min} &
\textbf{Max} & \textbf{Mean (SD)} &
\textbf{Length} \\
\midrule
1 & 1783 & 2  & 12 & 8.53 (1.54)  & 366 \\
2 & 1800 & 1  & 6  & 3.42 (0.77)  & 381 \\
3 & 1726 & 0  & 3  & 1.85 (0.82)  & 109 \\
4 & 1770 & 0  & 3  & 1.43 (0.94)  & 95  \\
5 & 1805 & 0  & 4  & 2.41 (0.97)  & 122 \\
6 & 1800 & 0  & 4  & 2.72 (0.97)  & 153 \\
7 & 1569 & 2  & 24 & 16.06 (4.59) & 168 \\
8 & 723  & 10 & 60 & 36.95 (5.75) & 605 \\
\bottomrule
\end{tabular}
\caption{Descriptive statistics of the AES dataset by task prompt. N is the total number of texts. Min and max scores, with their mean and standard deviation. Length is the average number of words per answer.}
\label{tab:aes_statistics}
\end{table}

\begin{table}
\centering
\small
\begin{tabular}{crrrrr}
\toprule
\textbf{Set} & \textbf{N} & \textbf{Min} &
\textbf{Max} & \textbf{Mean (SD)} &
\textbf{Length} \\
\midrule
1  & 1672 & 0 & 3 & 1.49 (1.05) & 47 \\
2  & 1278 & 0 & 3 & 1.73 (0.98) & 59 \\
3  & 1891 & 0 & 2 & 0.99 (0.69) & 48 \\
4  & 1738 & 0 & 2 & 0.69 (0.60) & 40 \\
5  & 1795 & 0 & 3 & 0.29 (0.60) & 25 \\
6  & 1797 & 0 & 3 & 0.25 (0.66) & 23 \\
7  & 1799 & 0 & 2 & 0.71 (0.82) & 41 \\
8  & 1799 & 0 & 2 & 1.13 (0.85) & 53 \\
9  & 1798 & 0 & 2 & 1.10 (0.76) & 50 \\
10 & 1640 & 0 & 2 & 1.18 (0.71) & 41 \\
\bottomrule
\end{tabular}
\caption{Descriptive statistics of the SAS dataset by task prompt. N is the total number of texts. Min and max scores, with their mean and standard deviation. Length is the average number of words per answer.}
\label{tab:sas_statistics}
\end{table}

%%%%%%%%%%%%%%%%%%%%%%%%
% LLM HYPERPARAMETERS
%%%%%%%%%%%%%%%%%%%%%%%%
\section{LLM Hyperparameters}
\label{app:llm-hyperparameters}

Table \ref{tab:llm_generation_params} shows the generation parameters used for each model. These are selected based on the ones provided in their respective documentation, when available.

\begin{table}[t]
\centering
\setlength{\tabcolsep}{3pt}
\resizebox{\columnwidth}{!}{%
\begin{tabular}{lcccccc}
\toprule
Model & Temp. & $p$ & $k$ & Min-$p$ & Pres. & Rep. \\
\midrule
Llama3.1-8B
& 0.6 & 0.90 & 40 & 0.0 & 0.0 & 1.1 \\
Gemma3-12B
& 1.0 & 0.95 & 64 & 0.0 & 0.0 & 1.0 \\
Qwen3-14B
& 0.7 & 0.80 & 20 & 0.0 & 0.0 & 1.0 \\
\bottomrule
\end{tabular}
}
\caption{Generation parameters used for each LLM.}
\label{tab:llm_generation_params}
\end{table}

%%%%%%%%%%%%%%%%%%%%%%%%
% INFERENCE COST
%%%%%%%%%%%%%%%%%%%%%%%%
\section{Inference cost}
\label{app:inference-cost}

Table \ref{tab:inference-cost} depicts the inference cost per LLM on average across task prompts using an NVIDIA H100 and vLLM 0.9.2 framework. Gemma3, Qwen3, and Llama3.1 took 5.7, 4.3, and 3.6 hours, respectively, to process both datasets, which on average is less than a second per sample. The difference between processing time per datasets is due to the longer length of AES answers, which are approximately six times longer than SAS answers.

\begin{table}[H]
\centering
\begin{tabular}{lcrrr}
\toprule
Dataset & Avg. Samples & G3 & Q3 & L3 \\
\midrule
AES & 1622 & 1514 & 1159 & 847 \\
SAS & 1720 & 836 & 646 & 615 \\
\bottomrule
\end{tabular}
\caption{Inference time in seconds for feature extraction per model averaged across task prompts. G3: Gemma3, Q3: Qwen3, L3: Llama3.1}
\label{tab:inference-cost}
\end{table}

Across both datasets, all task prompts, and all experimental configurations, training the interpretable models (e.g. Gradient Boosting) took approximately one hour in total, and training the transformer-based models took approximately 15 hours.

%%%%%%%%%%%%%%%%%%%%%%%%
% GENERATED QUESTIONS
%%%%%%%%%%%%%%%%%%%%%%%%
\section{Generated Questions}
\label{app:generated_questions}

Tables \ref{tab:questions_aes} and \ref{tab:questions_sas} list a sample of the rubric-based low-level binary questions generated by Qwen3 model for each task prompt.

\begin{table}[ht]
\centering
\small
\begin{tabular}{@{}p{0.03\linewidth} p{0.03\linewidth} p{0.84\linewidth}@{}}
\hline
\textbf{P} & N & \textbf{Sample of Generated Questions} \\
\hline

P1 & 8
& Does the answer include specific examples of computer effects? \\

& & Does the answer use an inappropriate tone for a newspaper letter? \\
\hline

P2 & 25
& Does the answer clearly present a main idea or position on censorship in libraries? \\

& & Does the answer include specific details, examples, or references to support its position? \\
\hline

P3 & 8
& Does the answer identify specific features of the setting (e.g., ``ghost town,'' ``high deserts,'' ``rough road ahead,'' ``abandoned factory'')? \\

& & Does the answer describe the cyclist's physical or emotional experience in response to the setting (e.g., ``working the handle of the rusted water pump,'' ``dehydrated state,'' ``sad, hopeless laugh'')? \\
\hline

P4 & 8
& Does the answer explain why the author concludes the story with the last paragraph? \\

& & Does the answer reference specific details from the story, such as the hibiscus, the geese, or the memory of the grandmother? \\
\hline

P5 & 6
& Does the answer explicitly describe the mood created by the author? \\

& & Does the answer provide a vague or overly general description of the mood? \\
\hline

P6 & 12
& Does the answer mention that most dirigibles used hydrogen, which is highly flammable, as a safety issue? \\

& & Does the answer mention that the winds on top of the building were constantly shifting and made mooring difficult? \\
\hline

P7 & 18
& Does the answer include a sentence or phrase that provides specific, relevant details related to the story and the topic of patience? \\

& & Does the answer include a sentence or paragraph that clearly focuses on the topic of patience or the experience of being patient? \\
\hline

P8 & 28
& Does the answer clearly state the main idea or focus of the story? \\

& & Does the answer include relevant, specific details that support the main idea? \\
\hline

\end{tabular}
\caption{Sample of low-level binary questions derived from the evaluation rubric for ASAP-AES dataset per prompt. P: Prompt, N: Total number of questions.}
\label{tab:questions_aes}
\end{table}

\begin{table}[ht]
\centering
\small
\begin{tabular}{@{}p{0.03\linewidth} p{0.03\linewidth} p{0.84\linewidth}@{}}
\hline
\textbf{P} & N & \textbf{Sample of Generated Questions} \\
\hline

P1 & 8
& Does the answer mention that the amount of vinegar used in each container is needed? \\

& & Does the answer mention that the type of vinegar used in each container is needed? \\
\hline

P2 & 7
& Does the answer suggest the student should have measured the initial length of the plastic samples or ensured they were all the same size? \\

& & Does the answer suggest the student should have performed additional trials or used the same number of weights for each sample? \\
\hline

P3 & 15
& Does the answer include a direct citation or paraphrase of a specific detail from the passage? \\

& & Does the answer explicitly mention pandas, koalas, or pythons as referenced in the passage? \\
\hline

P4 & 8
& Does the answer include a direct quotation from the passage that explains or supports the significance of ``invasive''? \\

& & Does the answer include a paraphrased statement from the passage that explains or supports the significance of ``invasive''? \\
\hline

P5 & 8
& Does the answer mention that mRNA exits the nucleus via a nuclear pore? \\

& & Does the answer mention that mRNA travels through the cytoplasm to the ribosome or enters the rough endoplasmic reticulum? \\
\hline

P6 & 11
& Does the answer mention selective permeability as a process used by the cell membrane to allow certain substances to move across? \\

& & Does the answer mention passive transport as the movement of substances from higher to lower concentration? \\
\hline

P7 & 6
& Does the answer identify one specific character trait of Rose? \\

& & Does the answer fail to identify a character trait of Rose? \\
\hline

P8 & 6
& Does the answer include a direct quote or paraphrase from the passage that directly supports the explanation of how background information about Mr. Leonard affects Paul? \\

& & Does the answer include a reference to the passage that is not specific or does not directly relate to the effect of Mr. Leonard's background on Paul? \\
\hline

P9 & 7
& Does the answer include a direct quotation from the passage that supports a claim? \\

& & Does the answer include a paraphrased piece of information from the passage that supports a claim? \\
\hline

P10 & 6
& Does the answer explicitly name one of the four colors (black, dark gray, light gray, or white) as the best paint color for the doghouse? \\

& & Does the answer describe how the chosen color might affect the inside of the doghouse (e.g., ``warmer,'' ``cooler,'' ``not too hot,'' ``not too cool'')? \\
\hline

\end{tabular}
\caption{Sample of low-level binary questions derived from the evaluation rubric for ASAP-SAS dataset per prompt. P: Prompt, N: Total number of questions.}
\label{tab:questions_sas}
\end{table}

%%%%%%%%%%%%%%%%%%%%%%%%
% PROMPTS
%%%%%%%%%%%%%%%%%%%%%%%%
\section{Prompts}
\label{app:prompts}

Prompts used for question generation, feature extraction, and zero-shot.

\begin{figure}[t]
{\scriptsize
\begin{spverbatim}
You are part of an educational research team analyzing {prompt_context}.
Your goal is to transform a scoring rubric into a set of observable, highlightable evidence types that can later be used to evaluate student responses.

# CONTEXT

You will receive:

1. Task prompt: The assignment the student was asked to respond to.
2. Scoring rubric: The criteria and score levels used to evaluate the response.

# OPERATIONALIZATION TASK

Follow these steps:

1. Read the task prompt to identify what the student is expected to do.
2. Determine how the rubric assigns scores:
   * **content-based**: scores depend on the presence or absence of specific listed content elements;
   * **holistic**: scores depend on broader qualities or recurring dimensions of performance across score levels.
3. If the rubric is content-based, create a single aspect named `"content-based"`.
   * Convert every distinct content element explicitly listed in the rubric or content guide into its own binary question, one-to-one.
4. If the rubric is holistic, identify the recurring aspects evaluated across score levels, then determine for each aspect whether it is primarily evaluated through:
   * local evidence that can be identified in one or more text spans, or
   * a global judgment that requires comparing multiple pieces of evidence across the response.
5. For holistic aspects, derive a set of observable evidence types that can be linked to exact text spans.
6. For each evidence type, generate one binary question that can be answered Yes/No and, when Yes, supported by one or more exact text spans.
7. Assign each evidence type a polarity:
   * positive: the span provides evidence of successful performance;
   * negative: the span provides observable evidence of a weakness or error.
8. Write every binary question in the form: "Does the answer ...?"

Evidence types must describe observable textual features rather than restating qualitative rubric labels.

# OUTPUT FORMAT

Return valid JSON only.

Use this structure:

{output_structure}

# MATERIALS

1. Task Prompt
'''{task_prompt}'''

2. Scoring Rubric
'''{rubric_description}'''
\end{spverbatim}
}
\caption{Question generation prompt}
\end{figure}

\begin{figure}[t]
{\scriptsize
\begin{spverbatim}
You are part of an educational research team analyzing {prompt_context}.
Your goal is to evaluate a student's answer using a set of binary assessment questions, taking into account the task prompt the student was asked to address.

# EVALUATION CONTEXT

You will receive:

1. Task prompt: The writing assignment the student was asked to respond to.
2. Binary assessment questions: The questions used to evaluate observable features of the student's answer.
3. Student answer: The student's response to the task prompt.

# EVALUATION TASK

Follow these steps:

1. Read the task prompt to identify what the student was asked to do.
2. Read the student's answer.
3. Evaluate each binary assessment question independently, using the task prompt to interpret task-specific requirements.
4. For each question:
   - assign **"yes"** if the student's answer explicitly satisfies the criterion;
   - assign **"no"** otherwise;
   - if the answer is **"yes"**, provide all supporting evidence by quoting one or more exact text spans from the student's answer;
   - if the answer is **"no"**, provide an empty evidence list.

Base each decision only on explicit text in the student's answer.

# OUTPUT FORMAT

Return valid JSON only.

Use this structure:

{output_structure}

# MATERIALS

1. Task Prompt
'''{task_prompt}'''

2. Binary Assessment Questions
'''{assessment_questions}'''

3. Student Answer
'''{student_answer}'''
\end{spverbatim}
}
\caption{Feature extraction prompt}
\end{figure}

\begin{figure}[t]
{\scriptsize
\begin{spverbatim}
You are part of an educational research team analyzing {prompt_context}.
Your goal is to evaluate and score a student's answer according to the scoring rubric, taking into account the task prompt the student was asked to address.

# SCORING CONTEXT

You will receive:

1. Task prompt: The writing assignment the student was asked to respond to.
2. Scoring rubric: The criteria you must use to assign a score.
3. Student answer: The student's response to the task prompt.

# EVALUATION TASK

Follow these steps before deciding on a final score:

1. Read the task prompt to identify what the student was asked to do.
2. Analyze the scoring rubric to understand the criteria and score levels.
3. Evaluate the student's answer against the scoring rubric, using the task prompt to interpret task-specific requirements.
4. Select the score that best represents the student's performance according to the rubric.

Base the score only on the provided task prompt, scoring rubric, and student answer.

# OUTPUT FORMAT

**Final Score:** [Return only a single numeric value between {min_score} and {max_score}]

Do not provide explanations, reasoning, commentary, or additional text.

# MATERIALS

1. Task Prompt
'''{task_prompt}'''

2. Scoring Rubric
'''{rubric_description}'''

3. Student Answer
'''{student_answer}'''
\end{spverbatim}
}
\caption{Zero-shot prompt}
\end{figure}

%%%%%%%%%%%%%%%%%%%%%%%%
% INTEPRETABLE MODELS HYPERPARAMETERS
%%%%%%%%%%%%%%%%%%%%%%%%
\section{Intepretable Models Hyperparameters}
\label{app:trained-hyperparameters}

Tables \ref{tab:hp_asapaes} and \ref{tab:hp_asapsas} show the specific hyperparameters used for training the interpretable models per dataset.

\begin{table}[t]
\centering
\setlength{\tabcolsep}{3pt}
\resizebox{\columnwidth}{!}{%
\begin{tabular}{lccc}
\toprule
Model & Base & Both & LLM \\
\midrule
AdaBoost
& lr=.5, n=50
& lr=.5, n=150
& lr=.1, n=50 \\

GradientBoost
& lr=.1, d=2, n=100
& lr=.1, d=2, n=100
& lr=.05, d=2, n=100 \\

Linear
& -- & -- & -- \\

RandomForest
& d=10, f=1, l=5
& d=10, f=1, l=5
& d=10, f=1, l=5 \\

Ridge
& $\alpha$=2
& $\alpha$=2
& $\alpha$=2 \\

Tree
& d=5, l=10
& d=5, l=10
& d=5, l=5 \\
\bottomrule
\end{tabular}
}
\caption{Selected hyperparameters for ASAP-AES.}
\label{tab:hp_asapaes}
\end{table}

\begin{table}[t]
\centering
\setlength{\tabcolsep}{3pt}
\resizebox{\columnwidth}{!}{%
\begin{tabular}{lccc}
\toprule
Model & Base & Both & LLM \\
\midrule
AdaBoost
& lr=.05, n=150
& lr=.1, n=50
& lr=.05, n=50 \\

GradientBoost
& lr=.05, d=2, n=250
& lr=.1, d=2, n=100
& lr=.05, d=3, n=100 \\

Linear
& -- & -- & -- \\

RandomForest
& d=10, f=1, l=1
& d=20, f=1, l=1
& d=10, f=1, l=1 \\

Ridge
& $\alpha$=.25
& $\alpha$=2
& $\alpha$=.05 \\

Tree
& d=5, l=10
& d=3, l=5
& d=5, l=1 \\
\bottomrule
\end{tabular}
}
\caption{Selected hyperparameters for ASAP-SAS.}
\label{tab:hp_asapsas}
\end{table}

%%%%%%%%%%%%%%%%%%%%%%%%
% HUMAN ANNOTATION LIKERT SCALES
%%%%%%%%%%%%%%%%%%%%%%%%
\section{Human Annotation}
\label{app:human-ann}

Tables \ref{tab:correctness-scale} and \ref{tab:fragments-scale} show the four-point Likert-scales used for evaluating the correctness of the answers and selected spans of text, respectively, extracted by Qwen3 model. Each scale goes from 1 (incorrect) to 4 (correct).

\begin{table}[t]
\centering
\begin{tabular}{c p{0.78\linewidth}}
\hline
\textbf{Score} & \textbf{Description} \\
\hline
1 & The answer is incorrect. \\
2 & The answer is somewhat incorrect, though it is debatable. \\
3 & The answer is somewhat correct, though it is debatable. \\
4 & The answer is correct. \\
\hline
\end{tabular}
\caption{Likert scale for evaluating answer correctness.}
\label{tab:correctness-scale}
\end{table}

\begin{table}[t]
\centering
\begin{tabular}{c p{0.78\linewidth}}
\hline
\textbf{Score} & \textbf{Description} \\
\hline
1 & Evidence is mostly or totally incorrect. \\
2 & Evidence is somewhat incorrect, as some part of it is confusing or misleading. \\
3 & Evidence is correct, but more relevant fragments are missing or the evidence is insufficient to support the answer. \\
4 & Evidence is correct and sufficient. \\
\hline
\end{tabular}
\caption{Likert scale for evaluating the relevance of supporting evidence.}
\label{tab:fragments-scale}
\end{table}

\end{document}